\documentclass{ws-ijalp}
\usepackage[super]{cite}
\usepackage{url}
\usepackage{multirow}
\usepackage{array}
\usepackage{kotex}   % Korean examples

\newcommand{\mb}{\texttt{\#\#}}
\newcommand{\bpe}{\texttt{@@}}
\newcommand{\prehh}{Pre\mb}
\newcommand{\posthh}{Post\mb}
\newcommand{\ko}[1]{{#1}}   % hook for formatting Korean examples

\begin{document}

\markboth{J. Ha, S. An \& H. Choi}{Morpheme Boundary Marker Placement in Korean–English NMT}

%%%%%%%%%%%%%%%%%%% Publisher's Area please ignore %%%%%%%%%%%%%%%%%%%%%%%
\catchline{}{}{}{}{}
%%%%%%%%%%%%%%%%%%%%%%%%%%%%%%%%%%%%%%%%%%%%%%%%%%%%%%%%%%%%%%%%%%%%%%%%%%

\title{Morpheme Boundary Marker Placement in Korean–English Neural Machine Translation}

\author{Jimin Ha\footnote{These authors contributed equally to this work.}\mbox{}\hspace{0.35em}, Sumin An\footnotemark[1],\hspace{0.35em} and Heeyoul Choi\footnote{Corresponding author.}}

\address{Handong Global University\\
Pohang, Gyeongbuk 37554, Republic of Korea\\
heeyoul@gmail.com}

\maketitle

%\begin{history}
%\received{(Day Month Year)}
%#\revised{(Day Month Year)}
%\end{history}

\begin{abstract}
Segmenting Korean words into morphemes before applying Byte Pair Encoding (BPE) has been shown to benefit neural machine translation (NMT), but how the resulting morpheme boundaries should be represented in the token sequence has received relatively little attention. We investigate this question by attaching a boundary marker (\mb) either to the morpheme that follows a boundary (Pre\mb, e.g., “학교~ \mb에”) or to the one that precedes it (Post\mb, e.g., “학교\mb ~에”), and contrast these strategies with two marking conventions for BPE boundaries. Using Transformer-based NMT models trained on approximately 1.6 million Korean–English sentence pairs, we observe BLEU differences of at most 0.24 points between the two BPE marking conventions, whereas Pre\mb+BPE outperforms Post\mb+BPE by 3.38 BLEU points on Korean-to-English test data. Pre\mb+BPE achieves the highest observed BLEU scores in both translation directions, with 24.1\% fewer duplicated vocabulary entries and 1.5\% fewer training tokens than Post\mb+BPE. These findings suggest that prefix marking may reduce boundary-induced fragmentation of lexical representations in Korean and highlight the importance of boundary representation in morphology-aware tokenization.
\end{abstract}


\section{Introduction}

Subword segmentation is a basic design decision in neural machine translation (NMT). Byte Pair Encoding (BPE)\cite{sennrich2016neural} and related methods\cite{schuster2012japanese,kudo2018sentencepiece} have become standard because they bound the vocabulary while mitigating the out-of-vocabulary problem. These methods are driven by frequency alone, however, and for agglutinative languages such as Korean they often split words at linguistically arbitrary positions\cite{lee2019exploration,lee2018comparing}. For example, BPE may segment ``\ko{스토리는}"(``story+TOP") into ``\ko{스토\bpe{} 리는}" rather than into the stem ``\ko{스토리}"(story) and the topic particle ``\ko{는}". The same concern has resurfaced with large language models, whose multilingual tokenizers segment many languages, including Korean, less efficiently than English \cite{rust2021good,petrov2023language}.

A well-established remedy is to segment Korean text into morphemes with a morphological analyzer before applying BPE, which has been shown to outperform plain BPE on several Korean NLP tasks, including Korean--English translation \cite{park2020empirical,jeon2023improving}.  Splitting a word into morphemes, however, raises a representational question that has received little attention: once a word is split, which token should carry the information that a split occurred? Subword tokenizers make this choice implicitly and inconsistently: the BPE implementation of Sennrich \textit{et al.}\cite{sennrich2016neural} appends a continuation marker to the \emph{preceding} piece (like \ko{스토\bpe{} 리는}), whereas WordPiece as used in BERT\cite{devlin2019bert} prepends a marker to the \emph{following} piece. For frequency-based pieces the choice may not matter much, but for morpheme boundaries it determines whether the marker falls on a lexical stem or on a grammatical morpheme.

In this paper, we examine this choice for Korean--English NMT. We mark morpheme boundaries with a dedicated symbol \mb, distinct from the BPE marker \bpe, and compare attaching it to the morpheme that follows the boundary (\prehh) with attaching it to the morpheme that precedes it (\posthh). To examine whether the effect of marker placement depends on the type of boundary, we also compare the two positions of the BPE marker without morphological analysis, providing two complementary pairwise comparisons. We train Transformer models\cite{vaswani2017attention} on each variant and evaluate them with BLEU in both translation directions, complemented by an analysis of the vocabulary, sequence lengths, and embeddings.

Our contributions are as follows: (1) we provide two complementary comparisons of boundary-marker placement for frequency-based BPE boundaries and morpheme boundaries in Korean–English NMT; (2) we observe that marker placement has a considerably greater impact on translation performance for morpheme boundaries than for BPE boundaries, particularly when Korean is the source language; and (3) we provide a linguistically motivated explanation of the observed differences through analyses of vocabulary duplication, sequence length, and illustrative lexical representations.

The remainder of this paper is organized as follows. Section~\ref{sec:background} reviews background and related work. Section~\ref{sec:method} describes the preprocessing and the marking schemes. Section~\ref{sec:experiments} reports the experiments, Section~\ref{sec:discussion} discusses the results, Section~\ref{sec:limitations} states the limitations of the study, and Section~\ref{sec:conclusion} concludes.

\section{Background and Related Work}\label{sec:background}

\subsection{Subword segmentation and boundary markers}

Because NMT systems use a vocabulary of limited size, words that do not appear in the training data cannot be represented directly. BPE, originally a data-compression algorithm,\cite{gage1994new} was adapted to NMT by Sennrich \textit{et al.}\cite{sennrich2016neural} to address this. Starting from individual characters, it repeatedly merges the most frequent pair of adjacent symbols into a new unit until the vocabulary reaches a predefined size. WordPiece\cite{schuster2012japanese,wu2016google} selects merges by likelihood rather than frequency, and the unigram language model of SentencePiece\cite{kudo2018subword,kudo2018sentencepiece} segments text probabilistically. All of these methods are data-driven and do not use linguistic knowledge of morpheme boundaries; Bostrom and Durrett\cite{bostrom2020byte} showed that BPE merges in particular often fail to align with morphological structure.

To allow the original text to be restored, segmenters record where a word was split. The subword-nmt implementation of BPE appends \bpe{} to every non-final piece of a word (e.g., \ko{스토\bpe{} 리는}), while WordPiece as used in BERT\cite{devlin2019bert} prepends \mb{} to every non-initial piece (e.g., \ko{스토 \mb리는}). In both conventions the marked and unmarked versions of the same string are separate vocabulary entries with separate embeddings, so the side on which the marker is placed determines which strings acquire two forms. This paper asks how this choice should be made when the boundaries are morphological.

All models in this study use the  Transformer\cite{vaswani2017attention}, the standard architecture for NMT and the basis of pre-trained language models such as BERT\cite{devlin2019bert} and GPT \cite{radford2018improving}. 

\subsection{Korean morphology}

Korean is an agglutinative language in which a space-delimited word (\textit{eojeol}) typically consists of a lexical stem followed by one or more grammatical morphemes such as case particles, verbal suffixes, and endings \cite{sohn1999korean}. For example, \ko{먹었다} (\textit{meog-eoss-da}, ``ate'') consists of the stem \ko{먹-} (``eat''), the past-tense suffix \ko{-었-}, and the sentence-final ending \ko{-다}. Korean morphemes are commonly classified as free or bound, and as lexical or grammatical \cite{choi2016korean,sohn1999korean}. Lexical morphemes such as nouns and verb stems form a large, open class, while grammatical morphemes such as particles and endings form a small, closed class that occurs with very high frequency. Because nouns in running text are frequently followed by a particle, the same noun stem appears both alone and in combination with many different particles. This distinction between an open class of stems and a closed class of grammatical morphemes is central to our analysis in Section~\ref{sec:discussion}.

\subsection{Morphology-aware subword segmentation}

Combining linguistic segmentation with subword methods has been explored for several morphologically rich languages. Huck \textit{et al.}\cite{huck2017target} compared suffix splitting, compound splitting, and BPE on the target side of English$\rightarrow$German NMT, and Ataman \textit{et al.}\cite{ataman2017linguistically} proposed a linguistically motivated vocabulary reduction for Turkish$\rightarrow$English NMT. For Korean, Lee \textit{et al.}\cite{lee2018comparing} compared BPE variants, Eo \textit{et al.}\cite{eo2021research} proposed separating syllable-final consonants before subword tokenization, and Park \textit{et al.}\cite{park2020empirical} showed that applying BPE after morphological analysis outperforms plain BPE across a range of Korean NLP tasks, including Korean-English translation. Jeon \textit{et al.}\cite{jeon2023improving} further combined linguistically informed subword tokenization with sub-character decomposition.

More recently, Lee \textit{et al.}\cite{lee2026morpheme} proposed a morpheme-based tokenizer that explicitly incorporates both inter-eojeol and intra-eojeol boundaries for Korean language modeling. While previous studies have primarily focused on incorporating morphological information into tokenization, our work examines a more specific representational choice: the placement of morpheme boundary markers in Korean–English neural machine translation.

These studies demonstrate the value of morphology-aware tokenization. To our knowledge, however, they do not directly compare prefix and postfix placement of morpheme boundary markers in Korean–English NMT. Our study focuses on this representational choice within a morpheme-aware BPE pipeline.

\section{Method}\label{sec:method}

\subsection{Preprocessing pipeline}

We segment Korean text in two stages: morphological analysis followed by BPE. BPE is still needed after morphological analysis because the number of distinct morphemes, especially lexical morphemes, is too large for a vocabulary of practical size. The English side is processed with BPE alone, as in standard practice.

We use the Okt (Open Korean Text) analyzer of the KoNLPy library\cite{park2014konlpy} for morphological analysis. The whole preprocessing consists of three steps:
\begin{romanlist}[(iii)]
\item \textit{Split}: the corpus is divided into training, validation, and test sets.
\item \textit{Tokenize}: punctuation marks (period, comma, question mark, and exclamation mark) are separated from adjacent words.
\item \textit{Morphological analysis and BPE}: Korean sentences are segmented into morphemes, the morpheme boundaries within each word are marked with \mb{} (Section~\ref{sec:marker}), and BPE (subword-nmt) is then learned and applied with \bpe{}.
\end{romanlist}

\subsection{Position of the morpheme boundary marker} \label{sec:marker}

We use a dedicated symbol \mb{} for boundaries produced by the morphological analyzer, so that they are distinguished from boundaries produced by BPE (\bpe) and the original text can be restored. We compare the two marking schemes shown in Table~\ref{tab:notation}. In \prehh, the symbol is attached to the \emph{beginning of the second} morpheme at each boundary within a word; in \posthh, it is attached to the \emph{end of the first} morpheme. Only boundaries inside a space-delimited word are marked; the first morpheme of a word is never marked in \prehh, and the last morpheme of a word is never marked in \posthh.

\begin{table}[ht]
\tbl{Morpheme boundary notations for the sentence \ko{나는 학교에 간다}
(``I go to school'').\label{tab:notation}}
{\begin{tabular}{@{}ll@{}} \toprule
Notation & Example sentence \\ \colrule
\prehh  & \ko{나~ \mb는 학교~ \mb에 간~ \mb다} \\
\posthh & \ko{나\mb~ 는 학교\mb~ 에 간\mb~ 다} \\ \botrule
\end{tabular}}
\end{table}

The two schemes carry the same information and produce the same number of tokens before BPE, but they assign the marker to different morphemes. Because a Korean word usually begins with a lexical stem and ends with grammatical morphemes, \prehh{} tends to place the marker on grammatical morphemes (\ko{\mb는}, \ko{\mb에}, \ko{\mb다}), while leaving eojeol-initial lexical stems unmarked, whereas \posthh{} tends to place it on stems (\ko{학교\mb}). Under \posthh, a noun stem therefore appears in two forms, \ko{학교} and \ko{학교\mb}, depending on whether a particle follows it.

\subsection{Compared methods}

We compare four preprocessing methods:
\begin{itemlist}
\item \textbf{BPE} (baseline): standard BPE, in which \bpe{} is attached to the end of the first piece after a split. No morphological analysis.
\item \textbf{BPEpre}: BPE in which \bpe{} is attached to the beginning of the second piece after a split. No morphological analysis.
\item \textbf{\prehh+BPE}: morphological analysis with \prehh{} marking, followed by standard BPE.
\item \textbf{\posthh+BPE}: morphological analysis with \posthh{} marking, followed by standard BPE.
\end{itemlist}

The four methods provide two complementary pairwise comparisons of boundary-marker placement. BPE and BPEpre compare marker placement for frequency-based boundaries, whereas Post\mb+BPE and Pre\mb+BPE compare marker placement for morphological boundaries. By comparing the performance differences within each pair, we investigate whether marker placement has a greater impact when the boundaries are linguistically meaningful.

\section{Experiments}\label{sec:experiments}

\subsection{Experimental setup and dataset}

We use a standard Transformer\cite{vaswani2017attention} with six encoder layers, six decoder layers, eight attention heads, a model dimension of 256, and a feed-forward dimension of 1,024. All models are implemented in PyTorch and trained with a batch size of 64 on a single NVIDIA GeForce GTX 1080 GPU. Each configuration was trained once, and the best checkpoint was selected based on the BLEU score on the validation set.

We use the entire AI Hub Korean--English parallel corpus\cite{aihub} (1,602,418 sentence pairs), split into 1,596,418 pairs for training and 3,000 pairs each for validation and testing. Translation quality is measured with BLEU (multi-bleu.perl) after reversing the model-specific subword and morpheme segmentation, using the same evaluation tokenization for all systems \cite{papineni2002bleu}.

\subsection{Vocabulary characteristics}

Table~\ref{tab:vocab} lists the coverage and size of the Korean vocabulary for each method. Vocabulary coverage is defined as the percentage of token occurrences in the preprocessed training corpus that are covered by the vocabulary. The vocabulary is constructed by selecting the most frequent tokens up to a predefined vocabulary size.
All four vocabularies have about 12,000 entries and cover more than 98\% of the data. 
\prehh+BPE achieves higher vocabulary coverage than \posthh+BPE (99.7\% vs. 98.6\%), indicating that fewer token occurrences fall outside the vocabulary. Although this difference may contribute to translation performance, the relationship between vocabulary coverage and BLEU is not consistent across all four methods.

\begin{table}[ht]
\tbl{Coverage and size of the Korean vocabulary.\label{tab:vocab}}{\begin{tabular}{@{}lcc@{}} \toprule
Preprocessing method & Coverage (\%) & Vocabulary size \\ \colrule
BPE (baseline)   & 99.9 & 12,002 \\
BPEpre           & 98.5 & 12,013 \\
\prehh+BPE       & 99.7 & 12,007 \\
\posthh+BPE      & 98.6 & 12,011 \\ \botrule
\end{tabular}}
\end{table}

A clearer difference between the two morpheme-marking schemes lies in vocabulary duplication, which occurs when the same lexical form is registered with and without the boundary marker (\mb), such as ``세상" and ``세상\mb". As shown in Table~\ref{tab:dup}, \prehh+BPE has 2,251 such entries and \posthh+BPE has 2,967, about 32\% more.

\begin{table}[ht]
\tbl{Number of marked–unmarked vocabulary pairs.\label{tab:dup}}
{\begin{tabular}{@{}lc@{}} \toprule
Method & Number of duplicates \\ \colrule
\prehh+BPE  & 2,251 \\
\posthh+BPE & 2,967 \\ \botrule
\end{tabular}}
\end{table}

Table~\ref{tab:dupex} shows how such duplicates arise. Under \prehh+BPE, the stem \ko{세상} (``world'') has the same form whether it stands alone or is followed by a particle, and the particles carry the marker (\ko{세상 \mb에는}). Under \posthh+BPE, the same stem appears as \ko{세상} when it stands alone and as \ko{세상\mb} when a particle follows, so both forms enter the vocabulary.

\begin{table}[ht]
\tbl{Examples of duplicated tokens.\label{tab:dupex}}
{\begin{tabular}{@{}ll@{}} \toprule
Method & Tokenized sentence \\ \colrule
\multirow{2}{*}{\prehh+BPE}
  & \ko{이 세상 만\bpe{}~ 물~ \mb이 모두 다 \ldots} \\
  & \ko{세상~ \mb에는 수많은 사람~ \mb이 \ldots} \\ \colrule
\multirow{2}{*}{\posthh+BPE}
  & \ko{이 세상 만\bpe{}~ 물\mb~ 이 모두 다 \ldots} \\
  & \ko{세상\mb~ 에는 수많은 사람\mb~ 이 \ldots} \\ \botrule
\end{tabular}}
\end{table}

\subsection{Translation results}

Table~\ref{tab:bleu} gives BLEU scores on the validation and test sets in both directions, Korean$\rightarrow$English (Ko--En) and English$\rightarrow$Korean (En--Ko).

\begin{table}[ht]
\tbl{BLEU scores of each preprocessing method.\label{tab:bleu}}
{\begin{tabular}{@{}lcccc@{}} \toprule
\multirow{2}{*}{Method} & \multicolumn{2}{c}{Validation} & \multicolumn{2}{c}{Test} \\
 & Ko--En & En--Ko & Ko--En & En--Ko \\ \colrule
BPE (baseline) & 38.14 & 19.92 & 37.04 & 18.80 \\
BPEpre         & 38.05 & 19.92 & 37.28 & 18.94 \\
\prehh+BPE     & \textbf{38.66} & \textbf{20.65} & \textbf{37.46} & \textbf{19.66} \\
\posthh+BPE    & 34.35 & 20.52 & 34.08 & 19.24 \\ \botrule
\end{tabular}}
\begin{tabnote}
Each configuration was trained once.
\end{tabnote}
\end{table}

\textit{Marker side for BPE boundaries.} BPE and BPEpre, which differ only in the position of \bpe, obtain almost identical scores: the largest difference is 0.24 BLEU (Ko--En test).

\textit{Marker side for morpheme boundaries.} In contrast, the two
morpheme-marking schemes differ considerably. \prehh+BPE obtains the highest score on every set and direction (Ko--En: 38.66/37.46; En--Ko: 20.65/19.66 on validation/test). Its gains over the BPE baseline are modest, 0.4--0.5 BLEU for Ko--En and 0.7--0.9 BLEU for En--Ko, and since each configuration was trained once they should be read as indicative rather than conclusive. \posthh+BPE, on the other hand, is 3.8 (validation) and 3.0 (test) BLEU below the baseline for Ko--En, a difference much larger than the gap between BPE and BPEpre. For En--Ko, \posthh+BPE is above the baseline but below \prehh+BPE.

The same change of marker side thus has almost no effect for BPE boundaries and a large effect for morpheme boundaries, and the effect is much larger when Korean is the source language. The following subsections examine the vocabulary and representations that may account for this difference; Section~\ref{sec:discussion} discusses possible explanations.

\subsubsection{Token efficiency}

As Table~\ref{tab:tokens} shows, \prehh{} and \posthh{} produce exactly the same number of tokens before BPE, since they differ only in where the marker is placed. After BPE, however, \prehh+BPE yields fewer tokens than \posthh+BPE on every data split (about 1.5\% fewer on the training set). This difference suggests that boundary-marker placement affects the efficiency of subsequent BPE segmentation. Both morphology-aware methods produce longer sequences than plain BPE, reflecting a potential trade-off between token efficiency and the preservation of linguistic structure. Nevertheless, \prehh+BPE achieves the highest observed translation performance.

\begin{table}[ht]
\tbl{Total number of Korean tokens for each preprocessing stage.\label{tab:tokens}}
{\begin{tabular}{@{}lrrr@{}} \toprule
 & Training & Validation & Test \\ \colrule
Words (eojeol)   & 25,442,820 & 47,861 & 47,228 \\
BPE              & 41,066,214 & 77,470 & 76,372 \\
\hline
\prehh           & 39,711,416 & 74,716 & 73,730 \\
\posthh          & 39,711,416 & 74,716 & 73,730 \\
\prehh+BPE       & 46,318,527 & 86,982 & 86,091 \\
\posthh+BPE      & 47,026,697 & 88,444 & 87,388 \\ \botrule
\end{tabular}}
\end{table}

\subsubsection{Embeddings of marked and unmarked forms}

Because the marked and unmarked forms of a string are separate vocabulary entries, the model must learn their relation from data. Table~\ref{tab:cos} shows the cosine similarity between the embeddings (encoder input of the Ko-En model) of the two forms of three common nouns, \ko{학교} (``school''), \ko{상태} (``state''), and \ko{경찰} (``police''). Under \prehh+BPE the marked form (e.g., \ko{\mb학교}) occurs only when the noun is a non-initial part of a word, such as the second element of a compound; under \posthh+BPE the marked form (\ko{학교\mb}) occurs whenever the noun is followed by a particle.

Although the cosine similarities are low under both schemes, they are consistently higher under \prehh+BPE (0.11–0.24) than under \posthh+BPE (0.02–0.05) for the three selected nouns. This observation suggests that boundary-marker placement may affect the consistency of learned lexical representations. Since the comparison covers only three nouns, we present it as an illustration rather than as general evidence.

\begin{table}[ht]
\tbl{Cosine similarity between embeddings of the marked and unmarked forms of the same noun.\label{tab:cos}}
{\begin{tabular}{@{}lclc@{}} \toprule
\prehh{} pair & Cosine sim. & \posthh{} pair & Cosine sim. \\ \colrule
\ko{학교}, \ko{\mb학교} & 0.1735 & \ko{학교}, \ko{학교\mb} & 0.0310 \\
\ko{상태}, \ko{\mb상태} & 0.2438 & \ko{상태}, \ko{상태\mb} & 0.0487 \\
\ko{경찰}, \ko{\mb경찰} & 0.1106 & \ko{경찰}, \ko{경찰\mb} & 0.0222 \\ \botrule
\end{tabular}}
\end{table}

\subsubsection{Grammatical morphemes}

The two schemes also differ in how grammatical morphemes are presented to the model. In Table~\ref{tab:gram}, \prehh marks the particles with \mb, whereas \posthh leaves these eojeol-final particles unmarked. The marker encodes position within an eojeol rather than grammatical category. In this example, the nominative particle in ``옷이" (``clothes+NOM") and the demonstrative ``이" (``these") in ``이 옷" (``these clothes”) receive the same token, ``이", under \posthh+BPE, whereas \prehh+BPE distinguishes them as ``\mb이" and ``이". The model can still learn to disambiguate such tokens from context, but \prehh provides the distinction explicitly.

\begin{table}[ht]
\tbl{Example of tokenization with \mb.\label{tab:gram}}
{\begin{tabular}{@{}l>{\raggedright\arraybackslash}p{0.78\textwidth}@{}} \toprule
\prehh  & \ko{매장 \mbox{\mb에는} 수많은 옷 \mbox{\mb이} 있는데 , 이 옷 \mbox{\mb은} 특별 \mbox{\mb하다} .} \\
\posthh & \ko{\mbox{매장\mb} 에는 수많은 \mbox{옷\mb} 이 있는데 , 이 \mbox{옷\mb} 은 \mbox{특별\mb} 하다 .} \\ \botrule
\end{tabular}}
\end{table}

\subsubsection{Translation examples}

Table~\ref{tab:examples} shows two Korean$\rightarrow$English examples with the tokens produced by each scheme. In the first example, \posthh+BPE translates \ko{비타민C} (``vitamin C'') as ``tooth C''; in the second, it translates \ko{의류} (``clothing'') as ``brush''. In both cases the mistranslated noun appears in its marked form (\ko{비타민\mb}, \ko{의류\mb}). This is consistent with the weak relation between marked and unmarked forms observed above, but two examples cannot establish a causal link, and they were selected for illustration rather than sampled systematically. In both examples, \prehh+BPE translates the noun correctly.

\begin{table}[ht]
\tbl{Translation examples with \prehh+BPE and \posthh+BPE.\label{tab:examples}}
{\begin{tabular}{@{}ll>{\raggedright\arraybackslash}p{0.6\textwidth}@{}} \toprule
Input & & \ko{철분과 비타민C는 함께 섭취하시는 게 좋습니다.} \\ \colrule
\multirow{2}{*}{Tokens}
  & \prehh+BPE  & \ko{\mbox{철\bpe{}} 분 \mbox{\mb과} 비타민 \mbox{\mb C} \mbox{\mb는} 함께 섭취 \mbox{\mb하시는} 게 좋습니다 .} \\
  & \posthh+BPE & \ko{\mbox{철\bpe{}} \mbox{분\mb} 과 \mbox{비타민\mb} \mbox{C\mb} 는 함께 \mbox{섭취\mb} 하시는 게 좋습니다 .} \\ \colrule
\multirow{2}{*}{Output}
  & \prehh+BPE  & It is recommended to take iron and vitamin C together. \\
  & \posthh+BPE & It's better to eat iron and \textit{tooth} C together. \\ \colrule\colrule
Input & & \ko{당신이 한국에서 프랑스 명품 의류를 수입하세요.} \\ \colrule
\multirow{2}{*}{Tokens}
  & \prehh+BPE  & \ko{당신 \mbox{\mb이} 한국 \mbox{\mb에서} 프랑스 명품 의류 \mbox{\mb를} 수입 \mbox{\mb하세요} .} \\
  & \posthh+BPE & \ko{\mbox{당신\mb} 이 \mbox{한국\mb} 에서 프랑스 명품 \mbox{의류\mb} 를 \mbox{수입\mb} 하세요 .} \\ \colrule
\multirow{2}{*}{Output}
  & \prehh+BPE  & You import French luxury clothing from Korea. \\
  & \posthh+BPE & You import French luxury \textit{brush} from Korea. \\ \botrule
\end{tabular}}
\end{table}

\section{Discussion}\label{sec:discussion}

\subsection{Why Marker Placement Matters More for Morpheme Boundaries}

The contrast between the BPE pair and the morpheme pair in Table~\ref{tab:bleu} can be partly explained by \emph{which strings acquire a second form}. With either convention, a string that occurs both with and without the marker needs two vocabulary entries with separately learned embeddings.

For BPE boundaries, split points are determined by frequency and are unrelated to the lexical--grammatical distinction. Whichever side carries \bpe, the strings that acquire a second form are a mixture of arbitrary pieces, and the cost of vocabulary duplication may be distributed more similarly under the two conventions. This is consistent with the near-identical scores of BPE and BPEpre.

For morpheme boundaries, the side of the marker is aligned with Korean word structure. Because a word typically begins with a lexical stem and continues with grammatical morphemes\cite{sohn1999korean}, \prehh{} places the marker mostly on grammatical morphemes, a small closed class. Lexical stems receive a second form only in comparatively rare positions, such as the second element of a compound. \posthh{} instead places the marker on whatever precedes a grammatical morpheme, which is usually a lexical stem; since nouns are very often followed by particles, a large part of the open class of frequent stems acquires a second form. The training occurrences of each such stem are then divided between two embeddings that, as Table~\ref{tab:cos} illustrates, need not end up close to each other. The larger number of duplicated entries (Table~\ref{tab:dup}) and the longer sequences after BPE (Table~\ref{tab:tokens}) are consistent with this account.

Vocabulary duplication may also affect vocabulary coverage. With a limited vocabulary size, additional representations of existing lexical units may displace other tokens. This provides another possible explanation for the lower vocabulary coverage of \posthh+BPE compared with \prehh+BPE, although the contribution of this factor to translation performance remains unclear.

\subsection{Asymmetry between translation directions}

\posthh+BPE loses three to four BLEU points relative to the baseline for Ko--En but not for En--Ko. We can only offer a hypothesis for this asymmetry, since our experiments do not isolate its cause. When Korean is the source language, the split representation of stems affects the encoder input directly: the model must map two weakly related embeddings of the same noun to the same meaning, and failures appear as lexical errors on content words, as in Table~\ref{tab:examples}. When Korean is the target language, the choice of a content word is driven by the English source, whose tokenization is unchanged by the Korean marker convention, and the choice between \ko{학교} and \ko{학교\mb} is made together with the decision whether a particle follows. The same vocabulary duplication may therefore be less harmful on the target side.

The lower vocabulary coverage of \posthh+BPE may also contribute to information loss when Korean is the source language.

\subsection{Implications for tokenizer design}

Our results suggest that prefix boundary marking may be preferable for morphology-aware tokenization in Korean, where lexical units are frequently followed by grammatical morphemes. This observation may also have implications for other predominantly suffixing languages.
This corresponds to the prefix convention of WordPiece rather than the suffix convention of the subword-nmt implementation of BPE. More generally, the results show that a choice that is inconsequential for frequency-based subwords can become consequential once boundaries carry linguistic meaning. As subword tokenization of Korean and other morphologically rich languages continues to receive attention in the context of multilingual language models \cite{rust2021good,petrov2023language}, such representational details are worth considering alongside the choice of segmentation algorithm.

\section{Limitations}\label{sec:limitations}

This study has several limitations. First, each configuration was trained once, and we do not report variance across random seeds or statistical significance tests; the small differences between \prehh+BPE and the baseline in particular should be interpreted with caution, whereas the gap between \posthh+BPE and the other methods for Ko--En is large relative to the differences among the other methods. Second, we use a single morphological analyzer, Okt, whose segmentation is relatively coarse; for example, it leaves many inflected predicates such as \ko{있는데} and \ko{좋습니다} unsegmented (Tables~\ref{tab:gram} and~\ref{tab:examples}). Finer analyzers might change the magnitude of the effects. Third, we use a single corpus, a single model size, and BLEU as the only translation metric. Fourth, the embedding comparison and the translation examples cover only a few selected cases and illustrate rather than establish the proposed explanation. Finally, we do not compare with other subword algorithms such as the unigram language model of SentencePiece.

\section{Conclusion}\label{sec:conclusion}

We studied how morpheme boundaries should be represented when morphological analysis is combined with BPE for Korean–English NMT. Our experiments show that the observed differences between prefix and postfix marking are considerably larger for morpheme boundaries than for conventional BPE boundaries, particularly when Korean is the source language. \prehh+BPE achieved the highest observed BLEU scores in both translation directions, whereas \posthh+BPE performed substantially worse than plain BPE for Korean-to-English translation. Vocabulary analysis suggests that prefix marking may reduce the fragmentation of lexical representations, decrease vocabulary duplication, and improve vocabulary coverage relative to postfix marking. These findings highlight the importance of boundary representation alongside segmentation in morphology-aware tokenization.

Future work includes investigating other morphological analyzers, subword algorithms, and agglutinative languages such as Japanese and Turkish, as well as examining how boundary representation interacts with the tokenizers of multilingual language models.

%\section*{Acknowledgements}
%This research was supported by the MSIT(Ministry of Science and ICT), Korea, under the National Program for Excellence in SW supervised by the IITP(Institute of Information & Communications Technology Planning \& Evaluation) in 2026"(2023-0-00055)

% TODO: confirm the official wording of the funding acknowledgement.

\bibliographystyle{ws-ijalp}
\bibliography{references}

@inproceedings{lee2019exploration,
  author    = {Lee, K. and Lee, H. and Kim, J. and Yun, H. and Ryu, W.},
  title     = {Exploration on Tokenization Method of Language Model for {Korean} Machine Reading Comprehension {(in Korean)}},
  booktitle = {Proceedings of the 31st Annual Conference on Hangul and Korean Information Processing},
  pages     = {197--202},
  address   = {Republic of Korea},
  year      = {2019}
}

@inproceedings{lee2018comparing,
  author    = {Lee, C. and Lee, D. and Hur, Y. and Yang, K. and Lim, H.},
  title     = {Comparing Byte Pair Encoding Methods for {Korean} {(in Korean)}},
  booktitle = {Proceedings of the 30th Annual Conference on Human and Language Technology},
  pages     = {291--295},
  address   = {Republic of Korea},
  year      = {2018}
}

@inproceedings{vaswani2017attention,
  author    = {Vaswani, Ashish and Shazeer, Noam and Parmar, Niki and Uszkoreit, Jakob and Jones, Llion and Gomez, Aidan N. and Kaiser, {\L}ukasz and Polosukhin, Illia},
  title     = {Attention Is All You Need},
  booktitle = {Advances in Neural Information Processing Systems 30},
  pages     = {5998--6008},
  address   = {Long Beach, CA, USA},
  year      = {2017}
}

@inproceedings{devlin2019bert,
  author    = {Devlin, Jacob and Chang, Ming-Wei and Lee, Kenton and Toutanova, Kristina},
  title     = {{BERT}: Pre-training of Deep Bidirectional Transformers for Language Understanding},
  booktitle = {Proceedings of the 2019 Conference of the North American Chapter of the Association for Computational Linguistics: Human Language Technologies},
  pages     = {4171--4186},
  address   = {Minneapolis, MN, USA},
  year      = {2019}
}

@techreport{radford2018improving,
  author      = {Radford, Alec and Narasimhan, Karthik and Salimans, Tim and Sutskever, Ilya},
  title       = {Improving Language Understanding by Generative Pre-Training},
  institution = {OpenAI},
  year        = {2018}
}

@inproceedings{sennrich2016neural,
  author    = {Sennrich, Rico and Haddow, Barry and Birch, Alexandra},
  title     = {Neural Machine Translation of Rare Words with Subword Units},
  booktitle = {Proceedings of the 54th Annual Meeting of the Association for Computational Linguistics},
  pages     = {1715--1725},
  address   = {Berlin, Germany},
  year      = {2016}
}

@article{eo2021research,
  author  = {Eo, S. and Park, C. and Moon, H. and Lim, H.},
  title   = {Research on Subword Tokenization of {Korean} Neural Machine Translation and Proposal for Tokenization Method to Separate Jongsung from Syllables {(in Korean)}},
  journal = {Journal of the Korea Convergence Society},
  volume  = {12},
  number  = {3},
  pages   = {1--7},
  year    = {2021}
}

@book{choi2016korean,
  author    = {Choi, H.-Y.},
  title     = {Korean Morphology {(in Korean)}},
  publisher = {Yeongnak},
  year      = {2016}
}

@inproceedings{park2014konlpy,
  author    = {Park, Eunjeong L. and Cho, Sungzoon},
  title     = {{KoNLPy}: {Korean} Natural Language Processing in {Python} {(in Korean)}},
  booktitle = {Proceedings of the 26th Annual Conference on Human \& Cognitive Language Technology},
  address   = {Republic of Korea},
  year      = {2014}
}

@misc{jeon2023improving,
  author       = {Jeon, T. and Yang, B. and Kim, C. and Lim, Y.},
  title        = {Improving {Korean} {NLP} Tasks with Linguistically Informed Subword Tokenization and Sub-character Decomposition},
  howpublished = {arXiv preprint arXiv:2311.03928},
  year         = {2023}
}

@misc{wu2016google,
  author       = {Wu, Yonghui and Schuster, Mike and Chen, Zhifeng and Le, Quoc V. and Norouzi, Mohammad and others},
  title        = {Google's Neural Machine Translation System: Bridging the Gap between Human and Machine Translation},
  howpublished = {arXiv preprint arXiv:1609.08144},
  year         = {2016}
}

@article{gage1994new,
  author  = {Gage, Philip},
  title   = {A New Algorithm for Data Compression},
  journal = {The C Users Journal},
  volume  = {12},
  number  = {2},
  pages   = {23--38},
  year    = {1994}
}

@inproceedings{kudo2018sentencepiece,
  author    = {Kudo, Taku and Richardson, John},
  title     = {{SentencePiece}: A Simple and Language Independent Subword Tokenizer and Detokenizer for Neural Text Processing},
  booktitle = {Proceedings of the 2018 Conference on Empirical Methods in Natural Language Processing: System Demonstrations},
  pages     = {66--71},
  address   = {Brussels, Belgium},
  year      = {2018}
}

@inproceedings{kudo2018subword,
  author    = {Kudo, Taku},
  title     = {Subword Regularization: Improving Neural Network Translation Models with Multiple Subword Candidates},
  booktitle = {Proceedings of the 56th Annual Meeting of the Association for Computational Linguistics},
  pages     = {66--75},
  address   = {Melbourne, Australia},
  year      = {2018}
}

@inproceedings{bostrom2020byte,
  author    = {Bostrom, Kaj and Durrett, Greg},
  title     = {Byte Pair Encoding is Suboptimal for Language Model Pretraining},
  booktitle = {Findings of the Association for Computational Linguistics: EMNLP 2020},
  pages     = {4617--4624},
  address   = {Online},
  year      = {2020}
}

@inproceedings{park2020empirical,
  author    = {Park, Kyubyong and Lee, Joohong and Jang, Seongbo and Jung, Dawoon},
  title     = {An Empirical Study of Tokenization Strategies for Various {Korean} {NLP} Tasks},
  booktitle = {Proceedings of the 1st Conference of the Asia-Pacific Chapter of the Association for Computational Linguistics and the 10th International Joint Conference on Natural Language Processing},
  pages     = {133--142},
  address   = {Suzhou, China},
  year      = {2020}
}

@inproceedings{huck2017target,
  author    = {Huck, Matthias and Riess, Simon and Fraser, Alexander},
  title     = {Target-side Word Segmentation Strategies for Neural Machine Translation},
  booktitle = {Proceedings of the Second Conference on Machine Translation},
  pages     = {56--67},
  address   = {Copenhagen, Denmark},
  year      = {2017}
}

@article{ataman2017linguistically,
  author  = {Ataman, Duygu and Negri, Matteo and Turchi, Marco and Federico, Marcello},
  title   = {Linguistically Motivated Vocabulary Reduction for Neural Machine Translation from {Turkish} to {English}},
  journal = {The Prague Bulletin of Mathematical Linguistics},
  volume  = {108},
  pages   = {331--342},
  year    = {2017}
}

@inproceedings{papineni2002bleu,
  author    = {Papineni, Kishore and Roukos, Salim and Ward, Todd and Zhu, Wei-Jing},
  title     = {{BLEU}: A Method for Automatic Evaluation of Machine Translation},
  booktitle = {Proceedings of the 40th Annual Meeting of the Association for Computational Linguistics},
  pages     = {311--318},
  address   = {Philadelphia, PA, USA},
  year      = {2002}
}

@misc{aihub,
  author       = {{AI Hub}},
  title        = {{Korean--English} Parallel Corpus},
  howpublished = {National Information Society Agency (NIA), \url{https://aihub.or.kr}},
  year         = {2020}
}

@book{sohn1999korean,
  author    = {Sohn, Ho-min},
  title     = {The {Korean} Language},
  publisher = {Cambridge University Press},
  address   = {Cambridge},
  year      = {1999}
}

@inproceedings{schuster2012japanese,
  author    = {Schuster, Mike and Nakajima, Kaisuke},
  title     = {{Japanese} and {Korean} Voice Search},
  booktitle = {Proceedings of the 2012 IEEE International Conference on Acoustics, Speech and Signal Processing},
  address   = {Kyoto, Japan},
  pages     = {5149--5152},
  year      = {2012}
}

@inproceedings{rust2021good,
  author    = {Rust, Phillip and Pfeiffer, Jonas and Vuli{\'c}, Ivan and Ruder, Sebastian and Gurevych, Iryna},
  title     = {How Good is Your Tokenizer? {On} the Monolingual Performance of Multilingual Language Models},
  booktitle = {Proceedings of the 59th Annual Meeting of the Association for Computational Linguistics and the 11th International Joint Conference on Natural Language Processing},
  address   = {Online},
  pages     = {3118--3135},
  year      = {2021}
}

@inproceedings{petrov2023language,
  author    = {Petrov, Aleksandar and La Malfa, Emanuele and Torr, Philip H. S. and Bibi, Adel},
  title     = {Language Model Tokenizers Introduce Unfairness Between Languages},
  booktitle = {Advances in Neural Information Processing Systems 36},
  address   = {New Orleans, LA, USA},
  pages     = {36963--36990},
  year      = {2023}
}

@inproceedings{lee2026morpheme,
  title = {Morpheme Matters: Morpheme-Based Subword
           Tokenization for Korean Language Models},
  author = {Lee, DongHyeok and Park, Jeongyeon
            and Cho, Kyungbeen and Lee, Jae Sung},
  booktitle = {Proceedings of the 19th Conference
               of the European Chapter of the
               Association for Computational
               Linguistics (Volume 2: Short Papers)},
  year = {2026},
  month = mar,
  address = {Rabat, Morocco},
  publisher = {Association for Computational Linguistics},
  pages = {297--306},
  doi = {10.18653/v1/2026.eacl-short.22},
  url = {https://aclanthology.org/2026.eacl-short.22/}
}

\end{document}